\RequirePackage[T1]{fontenc}
\documentclass[11pt,a4paper]{article}
\usepackage[margin=1in]{geometry}
\usepackage{amsmath,amssymb}
\usepackage{graphicx}
\usepackage[numbers]{natbib}

\usepackage[hidelinks]{hyperref}
\hypersetup{pdftitle={Vfly: Learning Visual Dynamics for Drone Flight},pdfauthor={Zhao Tao and Bailing Tian}}
\newcommand{\R}{\mathbb{R}}
\newcommand{\Zhat}{\widehat{Z}}

\begin{document}

\title{Vfly: Learning Visual Dynamics for Drone Flight}

\author{Zhao Tao\thanks{Email: \href{mailto:taozhao_1895@tju.edu.cn}{\texttt{taozhao\_1895@tju.edu.cn}}.}
\and Bailing Tian\thanks{Email: \href{mailto:bailing_tian@tju.edu.cn}{\texttt{bailing\_tian@tju.edu.cn}}.}}
\date{School of Electrical and Information Engineering\\Tianjin University, Tianjin, China}
\maketitle

\begin{abstract}

 Predicting visual evolution during drone flight requires accounting for both vehicle motion and the spatial structure of the observed scene. However, the underlying motion state is only partially observable from images. The challenge is to model how successive control inputs drive motion and how this evolution translates into spatial visual changes. We propose Vfly, a visual world-action model that couples control-driven latent dynamics with spatial visual prediction. Historical images and executed commands jointly initialize a latent predictive state. This state evolves recurrently under a prescribed sequence of future controls. A state-conditioned spatial readout combines the evolving state with historical visual features to predict dense future feature grids.

 The temporal correction mechanism further incorporates preceding predictions into subsequent feature estimates. The model operates without additional visual observations, externally supplied physical states, or explicit scene reconstruction during rollout. Simulation experiments demonstrate its ability to predict spatial visual evolution over multi-second flight horizons under prescribed controls.
\end{abstract}

\section{Introduction}

Conventional quadrotor dynamics models predict the evolution of the vehicle's motion state based on its current state and control inputs, providing a foundation for motion planning and control. However, state evolution during flight is not limited to vehicle motion; the visual state also evolves as the drone moves through the scene. This motivates developing a new visual dynamics model capable of predicting future visual state from flight history and future control inputs.
\begin{figure}[t]
\centering
\includegraphics[width=\textwidth]{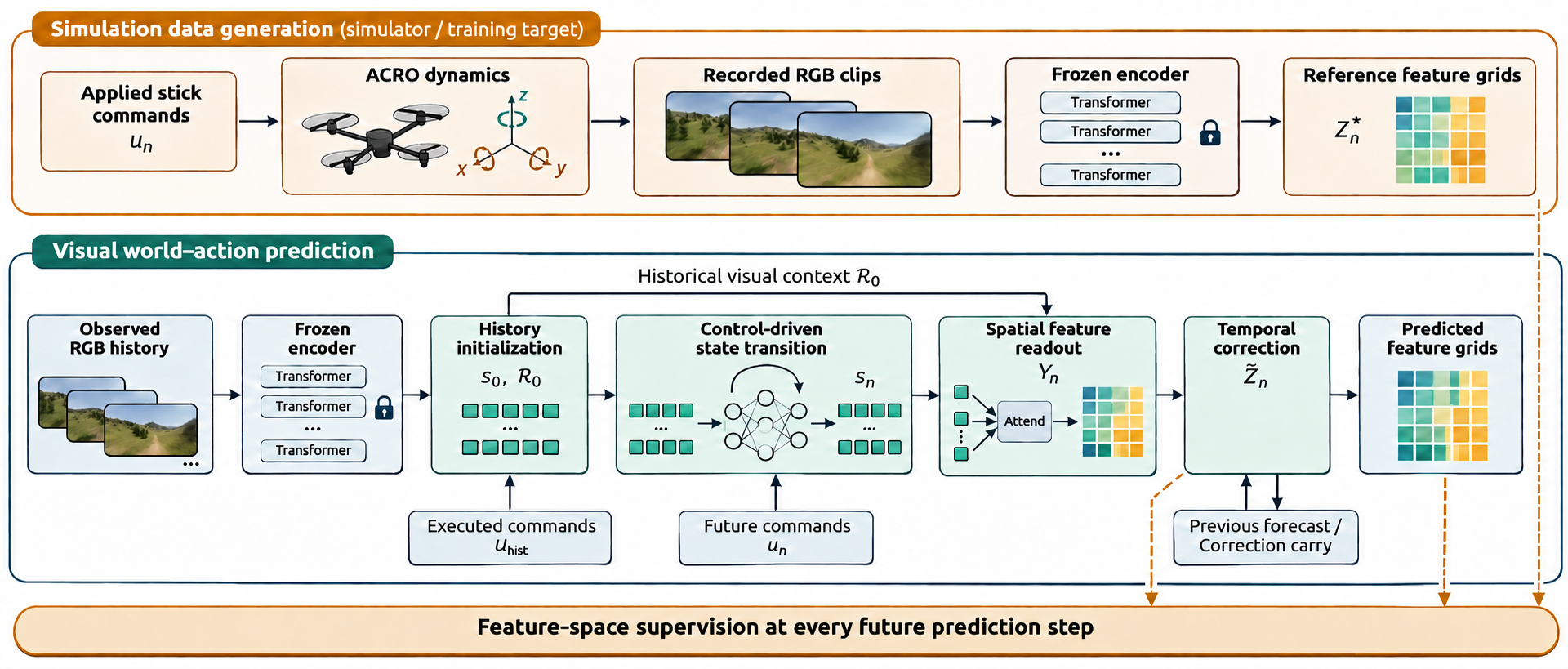}

\caption{Overview of Vfly. Observed images and executed commands initialize the predictive state and visual context, from which Vfly recursively predicts future feature grids through command-conditioned state transitions, spatial readout, and temporal correction. Recorded future clips provide feature-level supervision during training without entering the prediction rollout. The upper pathway illustrates simulator-based data generation.}
\label{fig:overview}
\end{figure}

Several modeling paradigms have been explored to characterize how visual observations evolve with vehicle motion. Scene-based methods explicitly model scene geometry and use rendering to predict camera observations from vehicle motion~\cite{song2020flightmare,adamkiewicz2022nerfnav}.
 Image-space approaches directly model visual changes in the image plane~\cite{lee2020pixelmpc}.  Learned latent-dynamics models offer another approach to modeling future visual information in a learned representation space, with applications in robot planning~\cite{assran2025vjepa2} and aerial racing and navigation~\cite{verraest2025skydreamer,zhang2026aeroact,yao2026dronewam}.

Against this background, we study the prediction of dense visual representations directly from FPV observation histories and flight commands, without requiring explicit scene reconstruction or externally provided global-position information as predictor inputs.

Our objective is to learn a history- and control-conditioned visual dynamics model for maneuvering flight. The central modeling problem is to capture the evolution of motion-dependent information under sequential control inputs and translate this evolution into spatially structured visual predictions.

Predicting the evolution of visual representations under vehicle motion involves three interrelated challenges, which become particularly pronounced during agile flight. First, a single image does not generally provide sufficient information to uniquely determine the vehicle's translational velocity or angular rate. Visually similar observations may therefore correspond to different underlying motion states and lead to different future visual outcomes even under identical control inputs. This makes preceding observations and executed-control history important for establishing a motion-aware temporal representation. Second, vehicle attitude and translational motion evolve through successive control responses, such that each command acts on the state produced by preceding commands. Predicting the ensuing motion therefore requires modeling the sequential and state-dependent effects of control inputs. Third, the evolution of motion alone is insufficient to determine future visual representations, as visual changes also depend on the spatial structure of the observed environment. Predicting these changes requires relating the evolving motion representation to spatial visual information while retaining relevant spatial cues from past observations.

Together, these challenges motivate a predictive framework that integrates history-conditioned motion representation, sequential control-dependent dynamics, and spatially structured visual prediction.

To address these challenges, we develop Vfly, a history-conditioned world--action model for agile flight. The model processes FPV observation history together with executed-control history to initialize a predictive state. During prediction, future control commands drive the evolution of its predictive state, while a spatial readout combines the propagated state with retained historical features to generate dense future visual representations. This formulation connects control-conditioned temporal evolution with spatially structured visual prediction, without requiring explicit scene reconstruction or an online estimate of the vehicle's physical state.

Vfly implements this formulation through a frozen video encoder and a recurrent world--action backbone. The encoder extracts spatial patch features from the observed FPV frames, The backbone assimilates these feature in temporal order, interleaving visual updates with control-driven state propagation under the excuted controls to initialize the predictive state.

During future rollout, a recurrent command encoder updates a carried control-response representation from its previous context and the current command. An action-conditioned slot-dynamics network then uses this representation to advance the predictive state under the ordered future commands. After each control-driven state transition, a query-based readout maps the propagated state to a dense feature grid. During training, the predicted feature grids are aligned with features extracted by the frozen encoder from the corresponding future observations.

\section{Related Work}

\label{sec:related-expanded}

\subsection{Physics-Based Modeling and Visual Prediction}

Quadrotor simulators such as Flightmare generate camera observations by combining physical-state simulation with environment rendering \cite{song2020flightmare}. NeRF-based navigation uses a pre-trained scene representation for trajectory planning and image-based state estimation \cite{adamkiewicz2022nerfnav}. PixelMPC models image-space dynamics by predicting the optical flow of selected image points for high-speed racing control \cite{lee2020pixelmpc}. These approaches relate vehicle motion to visual observations through scene representations or explicitly formulated observation dynamics, establishing structured mechanisms for modeling motion-induced visual changes.
\subsection{Learned World Models for Robotic Visual Prediction}

Action-conditioned world models learn to predict future observations or visual representations for robotic decision-making. V-JEPA 2-AC predicts visual features conditioned on end-effector states and pose-change actions for robotic planning \cite{assran2025vjepa2}. PiJEPA combines feature prediction with policy-guided planning, using policy-generated action proposals to guide world-model evaluation \cite{chahe2026pijepa}. These methods establish learned visual prediction as a basis for evaluating candidate actions.

 During agile flight, future visual observations depend jointly on the supplied controls and the vehicle's ongoing motion.
When prediction is based on visual observations and control inputs alone, the model needs to infer motion-relevant context from observation and executed-control histories and capture how this context evolves under subsequent controls to produce spatial visual changes.

\subsection{World Models for Aerial Control and Navigation}

Aerial visual-generation methods specify future motion through different conditioning signals. AirScape generates aerial observations from visual inputs and textual motion intentions \cite{zhao2025airscape}. ANWM conditions visual prediction on relative translations and yaw changes, incorporating depth- and pose-based reprojection priors \cite{zhang2025anwm}. Aero-World uses discretized future translational accelerations and angular velocities, with inertial-consistency supervision encouraging correspondence between specified motion and generated video \cite{alradi2026aeroworld}.

 These methods provide different forms of guidance for visual generation: textual intentions describe desired motion, whereas displacement or inertial sequences specify more concrete aspects of future motion. They therefore differ from the setting studied here, in which the predictor must connect executed flight commands to future visual changes through motion-relevant context inferred from observation and control histories.

Other aerial models incorporate motion measurements or task-specific information. AeroAct jointly models trajectory actions and visual consequences using local velocity, acceleration, and body-orientation information \cite{zhang2026aeroact}. Skytopia learns latent dynamics with motion-intention tokens and proprioceptive states to support navigation policies \cite{zhang2026skytopia}. For racing, SkyDreamer combines recurrent latent dynamics with gate segmentation, flight-plan vectors, and motion-related inputs, while using privileged-state decoding during training \cite{verraest2025skydreamer}. DiffDreamer couples an action-conditioned recurrent state-space model with physical-state simulation and incorporates structured task observations and odometry \cite{li2026diffdreamer}. These approaches exploit motion measurements, structured task observations, or auxiliary supervision to support the learning and prediction of aerial dynamics.

Navigation-oriented world-action models use visual prediction to support action generation. WorldFly jointly models future video and navigation actions expressed through movement and turning primitives \cite{zheng2026worldfly}, while WorldVLN uses autoregressive latent transitions and observations obtained after execution to generate waypoint actions \cite{zhao2026worldvln}. ForeFly predicts proximal and route-critical visual representations for navigation decisions \cite{wang2026forefly}. DroneWAM predicts goal-conditioned latent representations from visual, motion-state, and executed-action histories before generating future actions \cite{yao2026dronewam}. These formulations primarily organize visual prediction around navigation-oriented action generation, whereas Vfly treats future flight controls as conditioning inputs and dense spatial visual features as the prediction target.

These approaches distribute the modeling burden differently: explicit motion measurements assist state inference, prescribed trajectories or inertial sequences specify future motion, and task-specific representations retain information selected for navigation or racing. Vfly investigates the joint modeling of vehicle motion and spatial visual dynamics under continuous flight controls. It infers predictive context from image and executed-control histories, propagates that context under future controls, and predicts dense spatial features without requiring measured motion states, prescribed future trajectories, navigation goals, or a supplied scene map. The central modeling challenge is to capture evolving vehicle motion while retaining the scene information needed for spatial visual prediction.

\section{Learning Visual Flight Dynamics}

\label{sec:system-operation}
Vfly predicts future visual features by propagating a latent predictive state under a sequence of drone stick commands. The model evolution process consists of three stages: constructing the current predictive state from observed flight history, advancing this state under each future control command, and reading out future spatial features after every state transition. This organization separates the evolution of the predictive state from the generation of its visual output.

\subsection{Constructing the Initial Predictive State}

We use a common prediction interval $\delta t=1/60$~s for state propagation, feature readout, and temporal correction. The index $n$ counts prediction steps from the forecast origin, with $n=0$ denoting the final observed instant. A rollout of $H$ steps ends at time $H\delta t$.

The observed history contains a clip of $L=16$ images and the commands executed between their updates. A frozen LeVJEPA encoder~\cite{kuhn2026levjepa} produces contextual patch features
\begin{equation}
 X_{-L+1:0}=E_\phi(I_{-L+1:0}),\qquad X_j\in\R^{196\times1024}.
\end{equation}
Each $X_j$ is a $14\times14$ spatial grid with 1024 feature channels per location. These features represent the observed scene and provide the visual input for state initialization.

The same fixed encoder also constructs the reference targets. Let $\mathcal C_n^\star$ be the recorded $L$ frame clip ending at forecast offset $n$, and let $\operatorname{last}$ select its final-frame patch grid. Then
\begin{equation}\label{eq:target}
 Z_n^\star=\operatorname{last}(E_\phi(\mathcal C_n^\star)).
\end{equation}

The target clip contains the target frame and its preceding recorded frames, with no frames beyond the target time. The resulting feature therefore incorporates temporal context rather than representing an independently encoded still image. During development training, the fixed input and target features are precomputed. Future rollout uses the initialized state and supplied commands; it neither encodes predicted RGB frames nor reads future target clips.
The observed images and executed commands share the control time grid.
For each $j=-L+2,\ldots,0$, let
\begin{equation}
u_j=[u_j^{\mathrm{roll}},u_j^{\mathrm{pitch}},
     u_j^{\mathrm{yaw}},u_j^{\mathrm{throttle}}]\in\mathbb R^4
\end{equation}
denote the normalized ACRO-type stick command applied between
observations $j-1$ and $j$. The executed history is
$U_{\mathrm{hist}}=(u_{-L+2},\ldots,u_0)$; the first observed
image has no preceding command within this window.

To propagate the effects of future commands, the model
constructs a recurrent predictive state from the observed
images and executed controls. At prediction step $n$, this
state is represented as
\begin{equation}
s_n=(B_n,\chi_n),\qquad B_n\in\mathbb R^{N_s\times d}.
\end{equation}
The matrix $B_n$ contains $N_s$ latent state vectors of
dimension $d$, called state slots. During history processing,
these slots are updated by both executed controls and
observed patch features; during future prediction, they
evolve under the supplied commands. The context $\chi_n$
collects the recurrent command-encoding state and the
accumulated response context carried between transitions.
Both components are initialized from the observed flight
history and subsequently updated by the learned transition.

The history processor first incorporates $X_{-L+1}$ into the initial slots through an observation update, then processes the remaining feature grids in temporal order. For each subsequent observation $j$, the recurrent command encoder updates the command-response representation using the executed command $u_j$ and its preceding recurrent state. The slot-dynamics network uses this representation and the carried context to advance the slots to observation time $j$. The observation assimilator then corrects these propagated slots using $X_j$: self-attention exchanges information among the slots, while cross-attention retrieves visual information from the current patch grid and learned summaries of earlier observations. The resulting output is mapped to a residual correction and added to the slots. This sequence combines the response to the executed command with the corresponding visual information.

After incorporating the final historical observation,
the initialization procedure yields
\begin{equation}
(s_0,\mathcal R_0)
=
\mathcal I_\theta(X_{-L+1:0},U_{\mathrm{hist}}).
\end{equation}
Here, $\mathcal I_\theta$ denotes the history-processing
procedure comprising control-driven propagation and
visual observation updates. The resulting state
$s_0=(B_0,\chi_0)$ provides the initial slots and recurrent
response context for future state evolution.

The separate visual context $\mathcal R_0$ contains the
historical patch grids and their valid-patch masks,
providing spatially organized visual information for
feature readout. The slots summarize the evolving predictive
state, while the historical feature grids provide spatial
detail for visual readout. During future prediction, the supplied
commands advance the predictive state from $s_0$,
while $\mathcal R_0$ remains fixed. At each prediction
step, the readout transforms and retrieves information
from this context according to the propagated state
to produce future visual features. No future observation
is incorporated into the state.

\subsection{Forward Propagation of Future State}

Starting from the initialized state $s_0$, the model
processes the supplied future commands $u_1,\ldots,u_H$
in temporal order. Command $u_n$ acts over the interval
from $(n-1)\delta t$ to $n\delta t$, producing
\begin{equation}
s_n=\mathcal T_\theta(s_{n-1},u_n,\delta t),
\qquad n=1,\ldots,H.
\end{equation}

The transition reuses the command encoder and slot-dynamics
network employed during history processing. The recurrent
command encoder updates the command-response representation
from the current command $u_{n}$ and its preceding recurrent state.
The slot-dynamics network then uses this representation
and the carried context to advance $B_{n-1}$ to $B_n$.

This future propagation proceeds without observation updates.
Each resulting state $s_n$ is passed to the visual readout
to predict the feature grid at time $n\delta t$.

\subsection{Future Visual Feature Readout}

After each state transition, the visual readout combines the
propagated state $s_n$ with the initial readout context
$r_0=(s_0,\mathcal R_0)$ to generate a dense future feature grid.
At each output patch location, a query retrieves information from
the predictive slots and historical features,
which is fused with state
changes relative to $s_0$ to form the patchwise hidden conditions:

\begin{equation}
q_n=\mathcal Q_\theta(s_n,s_0,\mathcal R_0).
\end{equation}
Here, $\mathcal Q_\theta$ denotes the query-based retrieval,
projection, and fusion operations. Its output $q_n$ collects
the hidden feature changes and fused context used by the
subsequent feature prediction head.

The base prediction $Y_n\in\mathbb R^{196\times1024}$ combines a reference grid with a learned
change relative to the initial context:
\begin{equation}
\begin{aligned}
     Y_n={}\mathcal O_\theta(r_0)+W\bigl[\mathcal J_\theta(r_0,q_n)
           -\mathcal J_\theta(r_0,  \mathbf 0)\bigr],
\end{aligned}
\end{equation}

Here, $\mathbf 0$ denotes zero-valued conditions with the same structure and dimensions as $q_n$.
The mapping $\mathcal O_\theta$ generates a common reference
feature grid from the initial context $r_0$. The nonlinear
hidden fusion mapping $\mathcal J_\theta$ first concatenates $r_0$,
$q_n$, then applies a learned linear
transformation followed by GELU.

 The shared projection $W$
maps the difference term
to 1024 channels per patch,
producing the changes added to the reference feature grid.

 A temporal correction module refines the base grid $Y_n$ using the preceding forecast $\hat Z_{n-1}$. Its input $v_n$ concatenates the two grids and their difference with the pooled slot representation at step $n$ and an encoding of the current command $u_n$. The slot and command vectors are broadcast across patch locations to provide each patch with state and control context.

Two separate networks map $v_n$ to complementary corrections:
$\mathcal V_\theta$ predicts an adjustment for the current step,
while $\mathcal G_\theta$ predicts a correction rate accumulated
in a feature-grid carry $c_n$. The final prediction is computed as
\begin{align}
c_n &= c_{n-1}+\delta t\,\mathcal G_\theta(v_n),\\
\hat Z_n &= Y_n+\mathcal V_\theta(v_n)+c_n.
\end{align}
Each network applies LayerNorm, a linear transformation, GELU,
and an output projection independently at each patch, producing
a $196\times1024$ grid. Parameters are shared across patch
locations within each network. Initialization sets
$\hat Z_0=X_0$ and $c_0=0$. At each step, the predicted feature grid, pooled slots,
and accumulated carry are passed to the next readout.

\begin{figure}[t]
\centering
\includegraphics[width=0.79\textwidth]{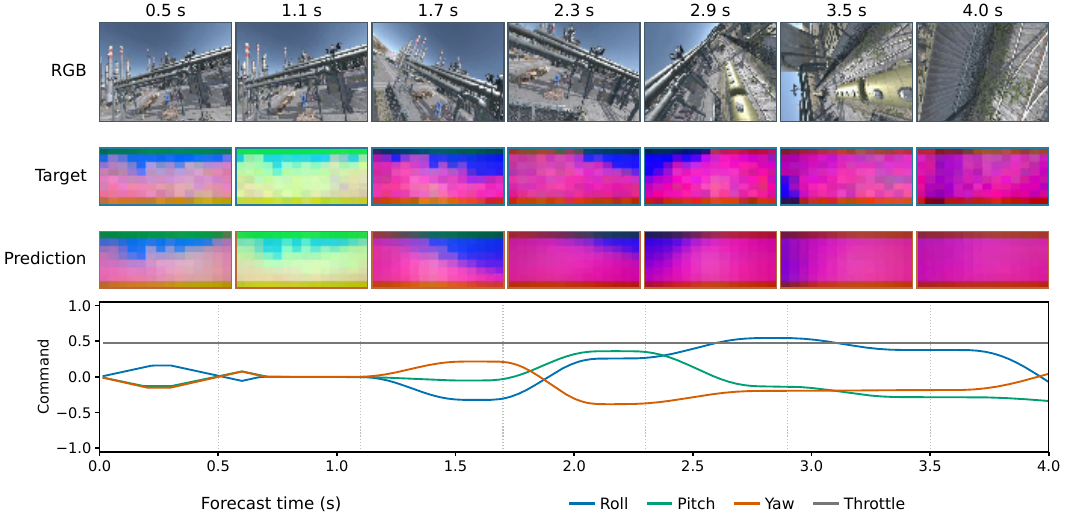}

\caption{Qualitative feature prediction during a maneuvering
flight. Each column shows the recorded image, reference feature
grid, and predicted feature grid at the same forecast time.
Reference and prediction use a shared PCA projection and color
scale; colors do not represent reconstructed RGB images.}
\label{fig:maneuver-sequence}
\end{figure}

\section{Training and  Evaluation}

\subsection{Data Collection and Training Setup}

We collect flight trajectories through manual stick control in a
Unity-based quadrotor simulator operating in ACRO mode.
Normalized roll, pitch, yaw, and throttle commands are converted
into flight motion through rate control, rotor response, and
rigid-body dynamics.

Images and applied commands are recorded synchronously at 60 Hz over 420 control steps, corresponding to 7 s.
Training samples are extracted from these sequences using sliding windows. Within each window,
the first 16 frames and the 15 commands executed between them
initialize the predictive state. The subsequent $H=240$
commands drive a 4.0 s rollout.

 Initial input and target features are precomputed using the frozen
LeVJEPA encoder according
to Eq.~\eqref{eq:target}.

The dataset comprises 7,776 trajectory segments for training and 300 for validation. Data are partitioned before sliding-window extraction to prevent overlapping windows from entering different splits.

We train the predictor using AdamW for 1,800 optimizer updates
with a batch size of four windows, a learning rate of $10^{-5}$,
and zero weight decay.

\subsection{Feature-Space Supervision}

The predictor is trained to match the reference feature grid at every future step of the $H$-step rollout. For each training window, the feature prediction loss is
\begin{equation}
\mathrm{MSE} _{\mathrm{feat}}
=\frac{1}{HPD}\sum_{n=1}^{H}\sum_{p=1}^{P}
\left\|\Zhat_{n,p}-Z_{n,p}^{\star}\right\|_2^2,
\end{equation}

where $\hat Z_{n,p},Z_{n,p}^{\star}\in\mathbb R^D$ denote the predicted and reference features at patch $p$ and forecast step \(n\), respectively, with $P=196$ and $D=1024$. The loss is averaged over forecast steps, spatial patches, and feature channels, and then over the windows in each minibatch. For evaluation, we compute feature MSE over valid, non-padding patches on held-out windows and report its variation with forecast time and its mean over the evaluated prediction horizon.

\subsection{Model Evaluation Results}

We evaluate the future-feature prediction performance of Vfly over a 4.0~s forecast horizon using 300 valid trajectory--forecast-time records from the validation subset.
As a baseline, persistence retains the last historical feature grid throughout the forecast horizon. We additionally evaluate predictions using mismatched control commands from alternative recorded trajectories while keeping the historical observations and reference features unchanged. The resulting feature MSEs are 0.13030 for persistence, 0.11829 for mismatched commands, and 0.04672 for Vfly with the recorded commands. Vfly reduces the mean prediction error by 64.1\% relative to persistence and by 60.5\% relative to the mismatched-command condition.

The recorded commands yield lower prediction errors in 230 of the 235 evaluated records (97.9\%), with a positive mean error reduction in each of the evaluated flights. These results show that Vfly improves future-feature prediction over static feature persistence and uses the supplied control commands to improve prediction accuracy under the evaluated conditions. The command comparison uses validation trajectories selected for contrasting control inputs.

\begin{figure}[t]
\centering
\includegraphics[width=0.84\columnwidth]{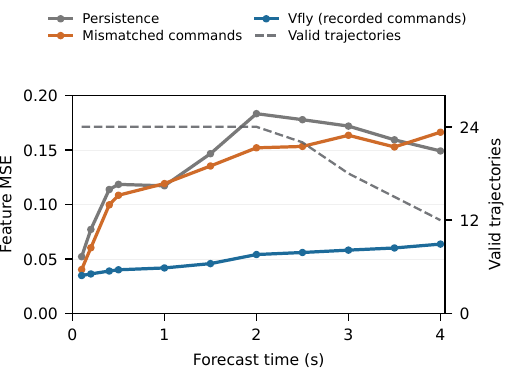}
\caption{Feature MSE on the validation set, using
the same valid reference patches for all conditions at each time.
The dashed line indicates the number of valid trajectories.}
\label{fig:horizon-mse}
\end{figure}

Figure 2 illustrates the predicted evolution of visual features
during a substantial change in camera orientation. The predicted
feature grids capture broad spatial changes observed in the
reference grids, although some local details are less distinct.
The reference and predicted features share the same PCA projection
and color scale for visualization. All quantitative errors are
computed over valid patches in the original 1,024-dimensional
feature space.

Figure 3 presents feature prediction error as a function of
forecast time. Vfly achieves lower MSE than persistence at every
evaluated time. Its MSE increases from 0.03497 at 0.1~s to
0.06380 at 4.0~s, remaining 57.3\% below persistence at the final
forecast time.

\section{Conclusion}

Vfly studies how to predict the visual consequences of a
specified control sequence during drone flight. Its central
formulation separates two roles of flight history: observed
images and executed commands establish the ongoing motion
context, while historical visual features provide spatial
information for predicting future views. Future commands
advance the learned state, from which the model predicts
spatial feature grids without receiving further images or
externally supplied motion states. In simulation, the model
produces 4.0~s forecasts whose displayed spatial changes
are consistent with the reference features during a
substantial maneuver. These results
establish the feasibility of the proposed visual prediction
task.

Future work will assess generalization across flight
environments and the utility of the predicted features
for motion planning.
\bibliographystyle{plainnat}
\bibliography{references}
\end{document}